\documentclass{article}

\usepackage{microtype}
\usepackage{graphicx}
\usepackage{booktabs}
\usepackage{hyperref}

\usepackage[preprint]{icml2026}

\usepackage{amsmath}
\usepackage{amssymb}
\usepackage{mathtools}
\usepackage{amsthm}
\usepackage[capitalize,noabbrev]{cleveref}

\theoremstyle{plain}
\newtheorem{proposition}{Proposition}

\newcommand{\pmt}[2]{#1\,$\pm$\,#2}
\newcommand{\Dhat}{\hat{D}}
\DeclareMathOperator{\KL}{KL}
\DeclareMathOperator{\TV}{TV}
\DeclareMathOperator{\ESS}{ESS}
\DeclareMathOperator{\Var}{Var}
\newcommand{\E}{\mathbb{E}}
\newcommand{\finding}[2]{\par\smallskip\noindent\fbox{\parbox{\dimexpr\linewidth-2\fboxsep-2\fboxrule\relax}{%
  \textbf{Finding #1.} #2}}\par\smallskip}

\icmltitlerunning{Gradient-Aware Scheduling: Coupling Curriculum and Staleness for Async Reinforcement Learning}

\begin{document}

\twocolumn[
  \icmltitle{Gradient-Aware Scheduling: Coupling Curriculum and Staleness \\ for Async Reinforcement Learning}

  \icmlsetsymbol{equal}{*}

  \begin{icmlauthorlist}
    \icmlauthor{Xinyu Zhang}{aff}
  \end{icmlauthorlist}

  \icmlaffiliation{aff}{Independent Researcher}

  \icmlcorrespondingauthor{Xinyu Zhang}{xinyzng@gmail.com}

  \icmlkeywords{Reinforcement Learning, Code Generation, Curriculum Learning, Asynchronous Training, Policy Optimization}

  \vskip 0.3in
]

\printAffiliationsAndNotice{}

\begin{abstract}
Asynchronous reinforcement learning trains a language-model policy on rollouts produced by older weights. Gradient-Aware
Scheduling (GAS) proposed to make that safe by tightening the allowed staleness exponentially with
task difficulty, on the argument that loss curvature grows exponentially with difficulty. We test the proposal
with a protocol built for the purpose: exact per-sample control of lag, evaluation on held-out problems, at
least four seeds for every main comparison, direct measurement of policy divergence, gradient alignment and
Fisher curvature, and 348 training runs on eight H200 GPUs. Three results stand out. \textbf{(1)} What matters
most is whether stale data are corrected at all: without the behaviour-policy ratio, training collapses to a
zero pass rate in 7 of 26 runs at lags of 2 to 16 updates; with the clipped ratio, lags up to 8 cost nothing and
lags of 16 to 32 cost 2.5 to 7.7 points of on-policy pass rate and nothing measurable on held-out problems.
\textbf{(2)} The original intuition survives as a statement about allocation: at a lag of 32, making only the
hard curriculum levels stale costs 5.8 points on those levels, while making only the easy levels stale costs
0.6. The mechanism is not curvature, and the unit is not a count of updates: the same lag of 4 is free on code
and costs 17 points on GSM8K, where the measured divergence is more than ten times larger. Sequence-level
divergence between the behaviour and current policy grows as $L^{0.98}\tau^{1.30}$ in the number of generated
tokens $L$ and the lag $\tau$, and the Fisher spectrum is flat to within a small factor where a 39-fold rise was
claimed. \textbf{(3)} The original remedy fails. In an emulated eight-actor system, every rule that discards
stale samples, including the original coupling rule, a version cap, and a divergence threshold of our own
design, lowers the pass rate (by 1.3 to 10.5 points), because what it discards is the long-response data that
drives learning; a learner that keeps everything matches synchronous training update for update while making
updates 1.9 times faster. A 7B model shows the same pattern. The practical recipe that remains is short: record
behaviour log-probabilities, clip, keep the data, and if lag must grow, spend it on short responses.
\end{abstract}

\section{Introduction}

Reinforcement learning from execution feedback has become a standard way to improve code models
\citep{le2022coderl,shojaee2023ppocoder,dou2024stepcoder}, and at scale its cost is dominated by generating and
executing rollouts. Asynchronous training removes the idle time of the collect-then-update loop by letting
actors generate continuously while the learner updates \citep{espeholt2018impala,fu2025areal}. The price is
\emph{staleness}: a rollout that finishes at learner version $v$ was produced by version $v-\tau$.

\citet{zhang2026gas} argued that the tolerable staleness falls exponentially
with task difficulty, because hard tasks sit in sharp regions of the loss landscape, and proposed
Gradient-Aware Scheduling (GAS): a difficulty-coupled rule that rejects a sample when its lag exceeds
$\eta_{\mathrm{base}}e^{-\lambda d}$, together with a bandit curriculum and execution-aware budgets. That
paper reported large gains. It also had weaknesses we now consider decisive. Its policy was evaluated on the
same problems it was trained on. Its difficulty axis, the fraction of a reference solution the policy must
write, is also an axis of response length. Its derivation of the exponential rule changed objective midway to
reach the stated exponent. Several of its supporting measurements were described but not shown, and its tables
were not mutually consistent.

This paper redoes the study so that each claim is tested by an experiment that could refute it. We keep the
setting: GRPO \citep{shao2024deepseekmath} on a 1.5B code model with LoRA adapters and the prefix-revelation
curriculum. We change the evidence. The policy is trained on MBPP and evaluated on held-out MBPP and HumanEval
problems. Staleness is imposed exactly, per sample, so that we can ask what happens when only some samples are
stale. Divergence, gradient alignment and curvature are measured rather than assumed. Every main comparison has
at least four seeds.

\finding{1}{\textbf{Correction decides everything.} Trained on stale samples without the behaviour-policy ratio,
the policy collapses to a zero pass rate in 7 of 26 runs at lags of 2 to 16 learner updates, and in three of
four runs on GSM8K at a lag of 4. With the clipped ratio, lags of 2 to 8 are indistinguishable from, or slightly
better than, on-policy training; lags of 16 and 32 lower the on-policy pass rate by 2.5 and 7.7 points and leave
held-out accuracy within noise (\cref{sec:controlled}).}

\finding{2}{\textbf{The coupling principle holds; its explanation does not.} If lag has to be spent, it is better
spent on the easy levels: at a lag of 32, stale hard levels lose 5.8 points on those levels while stale easy
levels lose 0.6 (\cref{sec:selective}). But divergence between the behaviour and current policy scales with the
number of generated tokens and the lag, $D \propto L^{0.98}\tau^{1.30}$, with per-token drift flat across levels,
and curvature does not grow exponentially (\cref{sec:mech}). Hard samples are exposed to staleness because they
are long, and they pay for it because they are where learning is still happening.}

\finding{3}{\textbf{Rejecting stale samples hurts.} In an emulated eight-actor system the original rule discards
every sample from the three hardest levels and lowers the on-policy pass rate by 7.4 points and held-out MBPP
accuracy by 6.3. A version cap and a divergence threshold in nats, which we expected to be the principled
replacement, also lose. The unfiltered asynchronous learner matches synchronous training at equal updates, makes
updates 1.9 times faster, and reaches a 75\% pass rate in 110\,s of virtual time against 145\,s
(\cref{sec:async}).}

We also contribute the theory that organises these results (\cref{sec:theory}), a free estimator of sequence
divergence that a PPO-style learner can log (\cref{eq:k}), and an engine that multiplexes sixteen independent RL
runs per GPU, which is what made a study of this size possible on one node (\cref{app:engine}).
\cref{app:claims} lists every claim of the GAS paper next to what we now measure.

\section{What staleness does to a policy-gradient step}
\label{sec:theory}

We write $x$ for a prompt, $y=(y_1,\dots,y_T)$ for a sampled response of (random) length $T=|y|$, and
$\pi_\theta(y|x)=\prod_{t=1}^{T}\pi_\theta(y_t\,|\,x,y_{<t})$ for the policy. The learner is at $\theta$; a stale
sample was drawn from the \emph{behaviour policy} $\pi_b=\pi_{\theta_{v-\tau}}$, the policy $\tau$ learner
updates ago. GRPO attaches to each sample a group-normalised advantage $A(x,y)$; we treat it as a bounded
signal, $|A|\le A_{\max}$, and write $g(\theta)=\E_x\E_{y\sim\pi_\theta}[A\,\nabla\log\pi_\theta(y|x)]$ for the
on-policy gradient.

Three estimators can be formed from stale data:
\begin{equation}
\begin{aligned}
\hat g_{\mathrm{naive}} &= \E_{\pi_b}[A\,\nabla\log\pi_\theta], \qquad
\hat g_{\mathrm{IS}} = \E_{\pi_b}[w\,A\,\nabla\log\pi_\theta],\\
\hat g_{\mathrm{clip}} &= \nabla\,\E_{\pi_b}\bigl[\min\bigl(wA,\ \mathrm{clip}(w,1\pm\epsilon)A\bigr)\bigr],
\end{aligned}
\label{eq:est}
\end{equation}
where $w=\pi_\theta(y|x)/\pi_b(y|x)$ is the importance ratio, applied per token in practice. The first ignores
that the data are stale; the second is unbiased but can have enormous variance; the third is PPO's surrogate
\citep{schulman2017ppo}, which GRPO inherits.

\subsection{Divergence accumulates over generated tokens}

Everything below is governed by how far the current policy has moved from the behaviour policy \emph{on the
sequences the behaviour policy produces}. Define the sequence divergence and its second-order counterpart
\begin{equation}
\begin{aligned}
D(x)&=\KL\bigl(\pi_b(\cdot|x)\,\|\,\pi_\theta(\cdot|x)\bigr),\\
D_2(x)&=\log\E_{y\sim\pi_b}\bigl[w(y)^2\bigr].
\end{aligned}
\end{equation}
Proofs of the propositions below are in \cref{app:proofs}.

\begin{proposition}[accumulation]
$D(x)=\E_{y\sim\pi_b}\bigl[\sum_{t=1}^{|y|}\KL\bigl(\pi_b(\cdot\,|\,x,y_{<t})\,\|\,\pi_\theta(\cdot\,|\,x,y_{<t})\bigr)\bigr]$.
If every per-token R\'enyi-2 divergence is at most $\rho$ and responses have at most $T_{\max}$ tokens, then
$D_2(x)\le\rho\,T_{\max}$.
\end{proposition}

Two consequences matter. First, only \emph{generated} tokens contribute: a long prompt, or a long revealed
prefix, adds nothing. Second, to first order $D(x)\approx\bar L(x)\cdot\bar\kappa(x)$, the expected number of
generated tokens times the mean per-token divergence $\bar\kappa$. A task that requires a long response is
therefore exposed to staleness in proportion to its length, whatever its difficulty.

\subsection{Bias of the uncorrected estimator, and why it runs away}

\begin{proposition}[naive bias]
Let $M=\sup_{x,y}\lVert A(x,y)\,\nabla\log\pi_\theta(y|x)\rVert$. Then
$\lVert\hat g_{\mathrm{naive}}-g\rVert\le M\sqrt{2\,\E_xD(x)}$.
\end{proposition}

The bound says the naive estimator is harmless when $D$ is small, but it understates what happens next. The
naive update ascends $\E_{\pi_b}[A\log\pi_\theta(y|x)]$, which is \emph{unbounded}: for a sample with $A<0$ it
rewards pushing $\pi_\theta(y|x)$ toward zero without limit. On-policy sampling is self-correcting, because a
response whose probability has been pushed down stops being sampled; a stale buffer keeps presenting it. Each
such step enlarges $D$, which enlarges the bias of the next step. We therefore expect, and in
\cref{sec:controlled} observe, not a graceful degradation but a divergence. The clipped surrogate removes
exactly this feedback: once $w_t<1-\epsilon$ on a negatively advantaged token its gradient is zero.

\subsection{What a corrected stale sample is worth}

\begin{proposition}[effective sample size]
For $n$ i.i.d.\ stale samples of one prompt with importance weights $w_i$, the normalised effective sample size
$\ESS/n=(\sum_iw_i)^2/(n\sum_iw_i^2)$ converges to $\exp(-D_2(x))$, and
$\Var[\hat g_{\mathrm{IS}}]\le M^2e^{D_2(x)}/n$.
\end{proposition}

For nearby policies $D_2\approx2D$ \citep{vanerven2014renyi}, so the information left in a corrected stale
sample decays as $\exp(-2\bar L\bar\kappa)$: \emph{exponentially in the number of generated tokens times the
per-token drift}. This is the one place where an exponential law is warranted, and its exponent is a
divergence, not a difficulty index.

\subsection{From a divergence budget to a staleness budget}

Locally, $\bar\kappa\approx\tfrac12\Delta^{\top}\bar F\Delta$ with $\Delta=\theta_v-\theta_{v-\tau}$ and $\bar F$
the per-token Fisher information averaged over the behaviour policy's histories. An adaptive optimiser moves
each coordinate by about the learning rate $\eta$ per step, so $\lVert\Delta\rVert$ grows between $\sqrt{\tau}$
(uncorrelated steps) and $\tau$ (persistent steps). We summarise this as
$\bar\kappa\approx c\,\eta^{a}\tau^{p}$ with exponents to be measured (\cref{sec:mech}). Requiring $D(x)\le\delta$
then gives the largest admissible lag
\begin{equation}
\tau^\star(x)=\Bigl(\frac{\delta}{c\,\eta^{a}\,\bar L(x)}\Bigr)^{1/p}.
\label{eq:budget}
\end{equation}

\cref{eq:budget} makes three predictions that the rest of the paper tests.
\begin{enumerate}
\setlength{\itemsep}{1pt}\setlength{\parsep}{0pt}\setlength{\topsep}{2pt}
\item The admissible lag depends on the \emph{sample} through its generated length and on the \emph{optimiser}
through its speed. It is not a function of task difficulty, except insofar as harder tasks need longer
responses.
\item A budget stated in learner updates does not transfer across learning rates, batch sizes or actor counts; a
budget stated in nats does.
\item In a prefix-revelation curriculum, where level $d$ reveals a fraction $r_d$ of a reference solution, the
generated length scales as $1-r_d$, so $\tau^\star(d)\propto(1-r_d)^{-1/p}$. Over five levels this hyperbola is
hard to tell from the exponential $\eta_{\mathrm{base}}e^{-\lambda d}$ of the original rule (\cref{fig:budget}):
the rule's shape is roughly right \emph{because difficulty was implemented as length}.
\end{enumerate}

\subsection{A free estimator of the sequence divergence}

A PPO-style learner already computes the token log-ratios. From them,
\begin{equation}
k(y)=\sum_{t=1}^{|y|}\bigl(w_t-1-\log w_t\bigr),\qquad
w_t=\frac{\pi_\theta(y_t\,|\,x,y_{<t})}{\pi_b(y_t\,|\,x,y_{<t})},
\label{eq:k}
\end{equation}
is non-negative term by term, and $\E_{y_t\sim\pi_b}[w_t-1-\log w_t]=\KL(\pi_b\,\|\,\pi_\theta)$ at that
history, so by Proposition~1 $\E_{y\sim\pi_b}[k(y)]=D(x)$. The learner can thus read off, at no extra forward
pass, an unbiased per-sample estimate of the quantity that Propositions~2 and~3 say matters. We average $k$
over the $G$ samples of a prompt group and use that as the group's measured divergence $\Dhat$.

\section{Experimental protocol}
\label{sec:setup}

\textbf{Task and data.} We train on the 463 problems of the MBPP train and validation splits
\citep{austin2021mbpp} whose reference solution passes its own tests, and evaluate on problems the policy never
trains on: the 499 verified MBPP test problems and all 164 HumanEval problems \citep{chen2021humaneval}. A
prompt shows the task and one of its three assertions; the reward is the fraction of the three assertions a
completion passes, and a completion \emph{passes} when it satisfies all of them. Programs run in a sandboxed
child process with resource limits and a 1.5\,s budget.

\textbf{Difficulty axis.} We keep the prefix-revelation curriculum of the original paper so that its claims can
be tested on its own terms. Level $d\in\{1,\dots,5\}$ pre-fills the response with the first
$r_d\in\{0.9,0.7,0.5,0.3,0\}$ of the reference solution's tokens and the policy writes the rest; level 5 is
generation from scratch. To separate difficulty from response length we add two axes that exist \emph{within}
level 5: the untrained policy's pass rate on each task (intrinsic difficulty) and the length of its
from-scratch solutions, each split at the median.

\textbf{Policy and optimiser.} Qwen2.5-Coder-1.5B-Instruct \citep{hui2024qwencoder} with rank-16 LoRA adapters
\citep{hu2022lora} on every attention and MLP projection (18.5M trainable parameters). GRPO
\citep{shao2024deepseekmath} with $B=30$ prompts and $G=8$ samples per learner update, sampling temperature 1,
group-normalised advantages, the token-mean clipped surrogate ($\epsilon=0.2$) with ratios taken against the
\emph{behaviour} policy's log-probabilities, no KL penalty, AdamW with gradient-norm clipping at 1, and one
optimiser step per batch. Unless stated, runs take 150 learner updates (36,000 sampled programs) at learning
rate $10^{-4}$; we also report $5\times10^{-5}$ and $2\times10^{-4}$. A 7B model of the same family and a second
task, GSM8K, are used in \cref{sec:other}.

\textbf{Three ways of being stale.} (i) \emph{Controlled delay}: every prompt group at level $d$ is trained on
exactly $\tau_d$ learner updates after it was generated. This isolates the effect of lag from every systems
detail and lets us make only some samples stale. (ii) \emph{Emulated asynchronous system}: a trace-driven
simulation of eight free-running actors and one learner in virtual time. An actor rollout is 15 prompt groups
of one level; its duration is $2.5\,\mathrm{s}+0.04\,\mathrm{s}\times(\text{decode steps})$, the latencies we
measured for this model on one H200; an update takes 1\,s; the learner consumes groups first-in-first-out. Lag
is then a distribution that depends on what was generated: long rollouts come back staler. Rollouts dispatched
within one learner-update interval are generated together. (iii) \emph{Synchronous rounds}, the usual GRPO loop
on the same hardware: collect four updates' worth of groups from the current policy, take four minibatch steps,
repeat.

\textbf{What we report.} The \emph{on-policy pass rate}: the fraction of sampled programs that pass, recorded
when they are generated, so it always describes the policy that produced them (not the stale data it is being
trained on). It aggregates thousands of samples per window and is our most sensitive measure. We also report
greedy pass@1 on the two held-out sets every 50 updates. Every main comparison is run with at least four seeds
(a few secondary conditions have two or three, as marked); we give means and 95\% confidence intervals across
seeds. Results are reported for every condition we ran.

\section{Results}

\subsection{Controlled staleness: corrected versus uncorrected}
\label{sec:controlled}

\begin{figure*}[t]
\centering
\includegraphics[width=\textwidth]{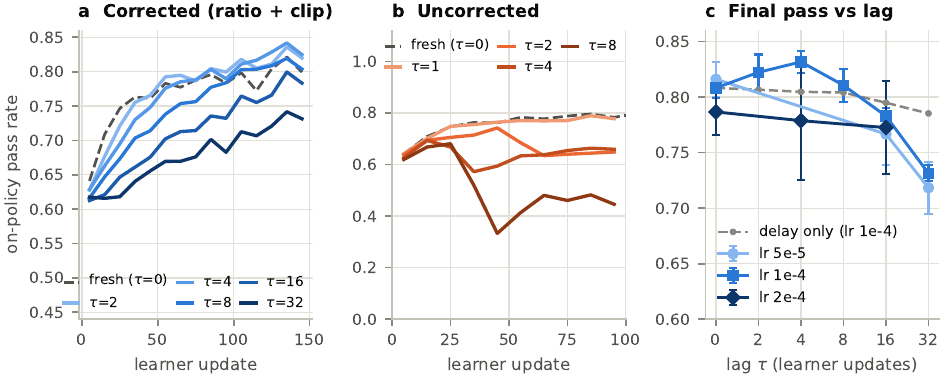}
\caption{\textbf{Controlled lag, learning rate $10^{-4}$.} On-policy pass rate over all five levels, mean of four
seeds. (a) With the behaviour-policy ratio and clipping, for lags from 2 to 32 updates. (b) Without correction,
six to eight seeds; curves are seed averages, and each downward step is a seed collapsing to zero. (c) Final
pass rate (updates 120 to 150) against lag for three learning rates, with 95\% intervals; the dashed line is
what the on-policy learning curve predicts if staleness cost nothing but the delay itself.}
\label{fig:controlled}
\end{figure*}

\textbf{Uncorrected stale gradients diverge.} \cref{fig:controlled}(b) trains on samples that are $\tau$ updates
old with the plain policy-gradient estimator. Collapse is abrupt and total: the pass rate goes to zero and the
measured divergence exceeds $10^{5}$ nats. It happened in one of six runs at a lag of 2, one of eight at a lag
of 4, two of six at a lag of 8, and both runs at a lag of 16 with the smaller learning rate; none of the six
runs at a lag of 1 collapsed. The lag-8 runs that survived finished 8 to 17 points below on-policy training. It
also happened in one of two runs of the emulated asynchronous system, whose lags are only 3 to 6 updates.
Collapse is a matter of chance at small lags and close to certain at large ones. This is the runaway predicted
in \cref{sec:theory}: the uncorrected objective rewards pushing the probability of a negatively advantaged
stale sample toward zero without limit.

\textbf{Corrected staleness is cheap.} With the clipped ratio the same lags are harmless
(\cref{fig:controlled}(a), \cref{tab:controlled}). Lags of 2, 4 and 8 finish at 82.2, 83.2 and 81.1\% against
80.8\% on-policy; the gain at $\tau=4$ is outside the seed interval. We attribute it to the clip: a strictly
on-policy learner that takes one step per batch always has ratio one, so its steps are never limited, whereas
any lag activates the trust region. Lags of 16 and 32 cost 2.5 and 7.7 points. Part of that is delay rather
than damage, since a learner at lag $\tau$ has simply seen $\tau$ fewer batches; reading the on-policy curve
$\tau$ updates earlier accounts for 1.3 and 2.3 points. The remainder, 1.2 and 5.4 points, is the cost of
training on divergent data through a clipped objective. Held-out accuracy does not separate the conditions at
all.

\textbf{The cost of a lag depends on the optimiser.} At $5\times10^{-5}$, lags of 16 and 32 cost 4.9 and 9.8
points; at $2\times10^{-4}$ a lag of 16 costs 1.4 (\cref{fig:controlled}(c)). The measured divergence at that
lag, meanwhile, rises by a factor of 39 across levels and learning rates (\cref{fig:budget}(a)). A budget of
``16 updates'' therefore names a different constraint in every configuration. The loss in pass rate does not
simply follow divergence across learning rates, because the learning rate also sets how fast an unclipped
on-policy learner moves and how much the clip slows a stale one. Divergence tells us which samples are far from
the current policy, not by itself how much a run will lose.

\subsection{Which samples may be stale?}
\label{sec:selective}

\begin{figure*}[t]
\centering
\includegraphics[width=\textwidth]{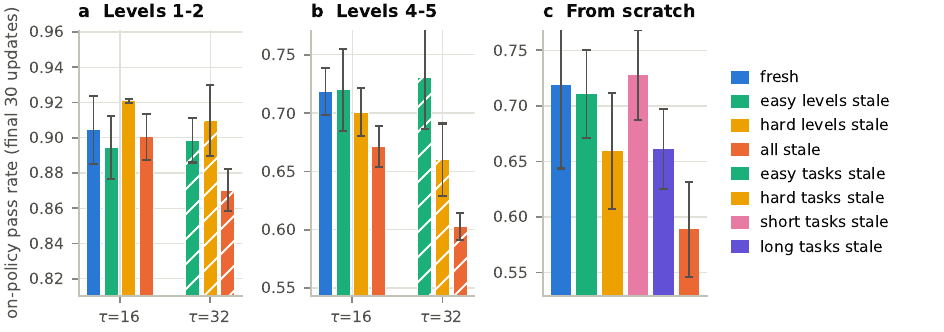}
\caption{\textbf{Selective staleness.} Final on-policy pass rate when only some samples are trained on at a lag
(solid bars: 16 updates; hatched: 32). (a, b) Prefix-revelation levels: effect on the easy levels and on the
hard levels. (c) From-scratch tasks only (lag 16, 100 updates), with the stale half chosen by the untrained
policy's pass rate (easy or hard) or by solution length (short or long). Four seeds, 95\% intervals.}
\label{fig:selective}
\end{figure*}

The original claim is about allocation: hard tasks need fresher data than easy ones. Controlled delay lets us
test it directly by making only some levels stale (\cref{fig:selective}, \cref{tab:selective}).

At a lag of 32 the asymmetry is clear. With stale hard levels, the hard levels finish at 66.0\% against 71.8\%
on-policy, a loss of 5.8 points; with stale easy levels, the easy levels lose 0.6 and the run as a whole is
indistinguishable from on-policy training (80.9 against 80.8). At a lag of 16 the same ordering appears. With
four seeds at the end of training it is within the seed intervals; with eight seeds over updates 70 to 100 it
is clear: stale hard levels finish at \pmt{63.5}{2.2}\% on the hard levels against \pmt{69.3}{1.5}\% on-policy,
while stale easy levels change nothing (\cref{tab:eight}). Uniform lag is worse than either selective
condition, because the fresh half keeps improving the shared policy. The original paper's principle, that
staleness should be spent on easy samples, is therefore supported, at lags well beyond those an eight-actor
system produces.

\textbf{Difficulty or length?} On from-scratch prompts split by the untrained policy's pass rate or by solution
length, stale hard (or long) tasks lose 14 to 16 points on their half and stale easy (or short) tasks 2 to 3. Hard
tasks are long, so the two cannot be separated here, and the stale halves have similar measured divergence, which
points to headroom: staleness costs where learning is still happening (\cref{app:extra}).

\subsection{Mechanism: divergence, length and curvature}
\label{sec:mech}

\begin{figure*}[t]
\centering
\includegraphics[width=\textwidth]{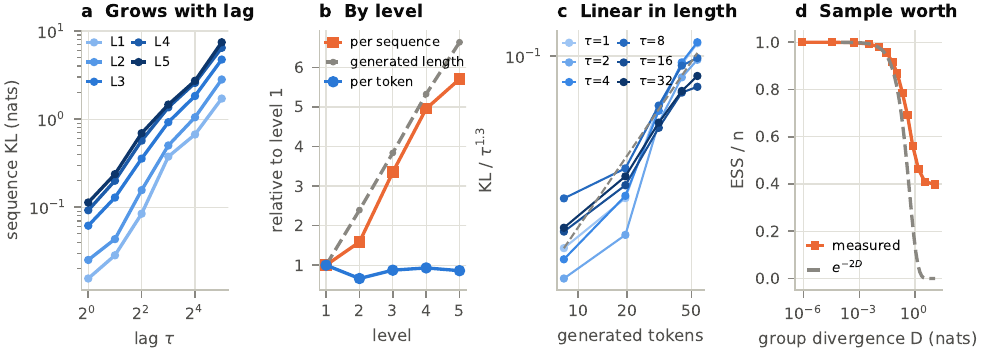}
\caption{\textbf{What staleness is.} (a) Sequence KL between a behaviour policy $\tau$ updates old and the
current policy, by level. (b) The same by level relative to level 1: per sequence it rises like the generated
length; per token it is flat. (c) Dividing by $\tau^{1.3}$ brings all lags onto a common trend of slope one in
generated tokens. (d) Effective sample size of a group of eight stale samples against its divergence.}
\label{fig:mech}
\end{figure*}

We saved the adapter weights at every update of one on-policy run and, for pairs of snapshots $\tau$ apart,
sampled 2,400 responses per lag from the older one and scored them under both, using full next-token
distributions so that the per-token KL is exact along each sampled history (\cref{fig:mech}).

\textbf{Divergence is length times lag.} Across the thirty level-by-lag cells,
$\log D=-6.27+0.98\log L+1.30\log\tau$ with $R^2=0.98$. The level-5 to level-1 ratio of sequence divergence is
3.9 to 8.3 depending on lag, against a ratio of 6.6 in generated tokens; per token, divergence at levels 2 to 5
is 0.66 to 0.93 of its level-1 value. An exponential in the level index also fits the level means (rate 0.39 per
level), which is how the original paper's regularity arises, but the level index has no meaning outside this
curriculum and tokens do. Within level 5 the picture is finer: at a lag of 8, responses of about 23, 41 and 92
tokens have sequence divergences of 0.88, 1.41 and 2.10 nats, and failing responses carry 1.1 to 3.2 times the
per-token divergence of passing ones. Length is the first-order term; how unsettled the policy is on a sample
is the second.

\textbf{The lag exponent sits between diffusion and drift.} Adapter weights move as $\tau^{0.90}$, nearly
ballistically, yet divergence grows as $\tau^{1.30}$ rather than the $\tau^{1.8}$ a quadratic expansion would
give: the local model over-predicts at large lags.

\textbf{Stale samples lose their worth as predicted.} The effective sample size of a stale group falls from
98\% of nominal at $D=0.01$ nats to 79\% at 0.2, 56\% at 0.75 and 41\% at 3.3 (\cref{fig:mech}(d)); the median
ratio $D_2/D$ is 2.5, close to the local value of 2 used in \cref{sec:theory}.

\textbf{The free estimator ranks well and averages badly.} The statistic $k$ of \cref{eq:k} is unbiased, but
90\% of its mass sits in the top 1\% of samples, so its mean is unusable. As a ranking it is excellent: across
7,200 groups its Spearman correlation with the exact sequence KL is 0.95, and thresholding either at 0.03, 0.1
or 0.3 nats makes the same keep-or-reject decision for 91 to 93\% of groups.

\textbf{Gradients from stale data stay aligned up to a lag of about 8.} Pooled over levels, the clipped stale
gradient has normalised alignment 1.04, 1.03, 0.80, 0.56, 0.33 and $-0.03$ with the fresh gradient at lags 1 to
32 (\cref{fig:grad}). At level 5 alignment is already 0.38 at a lag of 8, while at level 3 it is still 0.85.
This matches the training results: little is lost up to 8 updates, the long levels go first, and clipping
bounds the step without restoring the direction.

\textbf{Curvature does not grow exponentially with difficulty.} The GAS paper reported a top Hessian
eigenvalue growing as $e^{0.915d}$, a 39-fold rise from level 1 to 5, and tied the coupling exponent to it. The
curvature that converts parameter drift into divergence is the Fisher information, so that is what we measured.
Its top eigenvalue at levels 2 to 5 is 9.4, 3.2, 3.2 and 2.2 times its level-1 value, with no trend (fitted
rate 0.06 per level); its trace rises 5 to 8 times, in line with the generated length. These spectra come from
64 sequences per level at three checkpoints and are noisy, but they exclude a 39-fold rise.

\subsection{An emulated asynchronous system}
\label{sec:async}

\begin{figure*}[t]
\centering
\includegraphics[width=\textwidth]{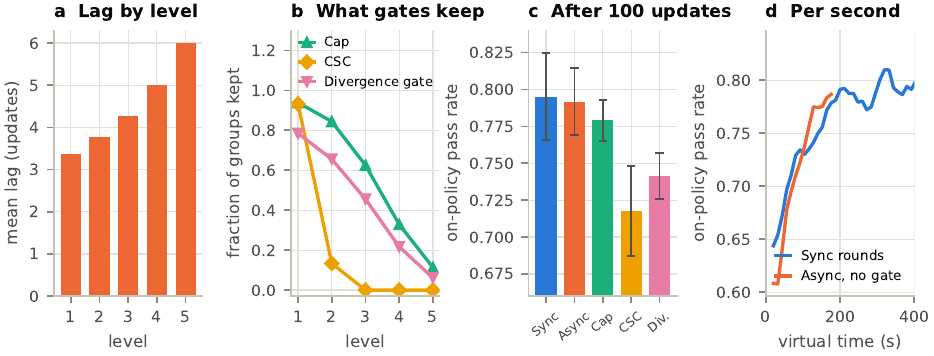}
\caption{\textbf{Emulated eight-actor system, learning rate $10^{-4}$.} (a) Mean lag of consumed groups by
level. (b) Fraction of groups each gate keeps, by level. (c) On-policy pass rate over updates 70 to 100, four
seeds, 95\% intervals: synchronous rounds, asynchronous without a gate, version cap $\tau\le4$, the original
coupling rule, and a divergence gate at 0.03 nats. (d) Pass rate against virtual wall-clock time.}
\label{fig:async}
\end{figure*}

We now let lag arise as it does in practice. Eight actors generate continuously, each rollout holding 15 prompt
groups of one level, and the learner updates whenever 30 groups are waiting. Long rollouts return later: mean
lag rises from 3.4 updates at level 1 to 6.0 at level 5, with a 95th percentile of 7 (\cref{fig:async}(a)). The
system therefore allocates staleness the wrong way round, most to the levels that tolerate it least, but stays
inside the range where corrected staleness is cheap.

\begin{table*}[t]
\caption{Emulated asynchronous system after 100 learner updates (on-policy pass rate over updates 70 to 100 and
held-out pass@1 at update 100, \%, four seeds, 95\% intervals). ``Kept'' is the share of consumed groups that
pass the gate; ``Time'' is the virtual wall-clock time to reach 100 updates; CSC rows give
$(\eta_{\mathrm{base}},\lambda)$. All asynchronous rows use the clipped behaviour-policy ratio.}
\label{tab:async}
\centering
\small
\begin{tabular}{lcccccc}
\toprule
Learner & Kept & All levels & Level 5 & MBPP test & HumanEval & Time (s) \\
\midrule
Synchronous rounds & 100\% & \pmt{79.5}{2.9} & \pmt{70.6}{3.3} & \pmt{57.9}{5.0} & \pmt{70.4}{6.7} & 388 \\
Asynchronous, no gate & 100\% & \pmt{79.2}{2.3} & \pmt{67.7}{3.7} & \pmt{59.7}{1.7} & \pmt{73.9}{3.2} & 206 \\
\midrule
Version cap, $\tau\le4$ & 56\% & \pmt{77.9}{1.4} & \pmt{62.2}{4.1} & \pmt{57.4}{1.8} & \pmt{70.9}{5.7} & 195 \\
Version cap, $\tau\le2$ & 5\% & \pmt{68.7}{1.9} & \pmt{49.6}{4.2} & \pmt{54.5}{1.7} & \pmt{70.3}{6.3} & 241 \\
CSC (8, 0.5), original & 20\% & \pmt{71.8}{3.1} & \pmt{52.9}{7.2} & \pmt{53.4}{1.5} & \pmt{68.0}{3.9} & 221 \\
CSC (16, 0.5) & 42\% & \pmt{74.8}{1.0} & \pmt{57.0}{7.1} & \pmt{55.8}{2.2} & \pmt{70.4}{2.8} & 218 \\
CSC (12, 0.25) & 64\% & \pmt{77.1}{1.9} & \pmt{61.0}{3.7} & \pmt{57.5}{2.8} & \pmt{73.8}{3.6} & 213 \\
Divergence gate, $\Dhat\le0.03$ & 42\% & \pmt{74.1}{1.5} & \pmt{57.9}{6.3} & \pmt{55.8}{2.2} & \pmt{70.3}{7.7} & 230 \\
Divergence gate, $\Dhat\le0.01$ & 38\% & \pmt{73.4}{3.1} & \pmt{57.7}{10.7} & \pmt{54.9}{4.0} & \pmt{73.6}{4.1} & 224 \\
\bottomrule
\end{tabular}
\end{table*}

\textbf{Asynchrony itself is free.} With the clipped ratio and no gate, the asynchronous learner reaches the
same on-policy pass rate as synchronous rounds after the same number of updates (79.2 against 79.5\%) and at
least the same held-out accuracy, and it completes those updates in 206\,s of virtual time instead of 388\,s, a
factor of 1.9 (\cref{tab:async}). The speed comes from two places: actors never wait for the learner or for
each other, and a rollout of one level does not wait for the longest response of another. Measured as pass rate
per second the lead is smaller, because both learners flatten out near 79\%: the asynchronous learner reaches
75\% in 110\,s against 145\,s and 78\% in 160\,s against 180\,s (\cref{fig:async}(d)). Level 5, the stalest
level, is 2.9 points lower than under synchronous training, within the seed interval.

\textbf{Every gate loses.} The original rule with its published constants admits a level-$d$ group only if its
lag is at most $8e^{-d/2}$, that is 4.9, 2.9, 1.8, 1.1 and 0.7 updates. In a system whose lags are 3 to 6 it
keeps 93\% of level 1, 13\% of level 2 and nothing above (\cref{fig:async}(b)); the policy then trains almost
only on the easiest completions and finishes 7.4 points lower on-policy and 6.3 lower on held-out MBPP.
Rescaling the constants to this system's lags recovers part of the loss and never all of it. A plain version
cap behaves the same way in milder form. So does the divergence gate we designed as the principled replacement:
it is stated in nats and needs no difficulty label, and it still discards 94\% of level-5 groups, because those
are the divergent ones. The data a gate removes are the long responses, which are where most of the learning
signal is. At these lags the clipped objective already limits what a stale sample can do, and nothing is gained
by also removing it. At $2\times10^{-4}$ the ordering is the same: 79.4\% without a gate, 78.1\% for synchronous
rounds, 76.1\% for the version cap and 69.9\% for the original rule.

With 32 actors, where lags are 18 to 22 updates, the unfiltered learner is again the best, and the divergence gate
matches it while keeping 15\% of the groups (\cref{tab:highlag}).

\subsection{A second domain and a larger model}
\label{sec:other}

The prefix curriculum itself does not help, and held-out gains are modest and learning-rate sensitive
(\cref{app:extra}).

\textbf{A second domain: the same lag, a very different cost.} We repeated the controlled experiment on GSM8K
\citep{cobbe2021gsm8k} with Qwen2.5-1.5B-Instruct, where the reward is an exact match of the final number and
responses run to about 200 tokens (\cref{tab:gsm}). On-policy training lifts held-out accuracy from 26.2 to
\pmt{71.1}{1.5}\%, much of it in the first 30 updates as the policy learns the answer format. Here even a lag
of 1 with the clipped ratio costs 8.6 points on-policy and 6.2 held-out; a lag of 4 costs 17.0 and 11.9, and a
lag of 16 costs 34.9 and 21.7, with large variation between seeds at the intermediate lags. Without correction,
three of four runs at a lag of 4 fall to zero and the fourth to 26\%, and one of two runs at a lag of 1
collapses. The measured divergence explains the difference from code: at a lag of 4 the median group divergence
is 0.57 nats, against 0.015 for the code task (0.045 at its level 5), because responses are several times
longer and the policy is moving faster. On code, 0.57 nats corresponds to a lag well beyond 16. A cap of ``4
versions'' tuned on one of these tasks would be wrong by an order of magnitude on the other; a threshold in
nats would not.

\textbf{A larger model.} We repeated the main experiments with Qwen2.5-Coder-7B-Instruct (learning rate
$5\times10^{-5}$, 80 updates; \cref{tab:big}). The untrained 7B model is much stronger, and RL moves its
held-out accuracy little, but the staleness results repeat. With the clipped ratio, lags of 4, 16 and 32 cost
2.6, 5.1 and 7.3 points of on-policy pass rate and nothing held-out. At a lag of 32, stale hard levels lose 8.8
points on the hard levels and stale easy levels lose 1.4 on the easy levels. In the emulated eight-actor system
the original rule again keeps under a fifth of the groups, almost none of them from levels 3 to 5, and finishes
5.3 points below the unfiltered learner; the version cap loses 2.2. The divergence gate keeps 72\% of the
groups here and is level with no gate over the updates both ran (83.3 against 83.8\% over updates 30 to 50);
synchronous rounds reach 84.5\% at that point and need 208\,s of virtual time for 50 updates against 110\,s.
One result differs in degree. Uncorrected training did not collapse within 80 updates at this learning rate at
any lag from 2 to 16 (14 runs), although the level-5 divergence at a lag of 16 reached 2.0 nats against 0.07
for the corrected learner and held-out MBPP fell to 73.6\%. At $10^{-4}$, one of four uncorrected runs at a lag
of 4 lost all held-out accuracy. Collapse without correction is a risk that grows with learning rate, response
length and run length, not a certainty.

\section{What to do in practice}
\label{sec:recipe}

The experiments reduce the original three-component recipe to a shorter one.
\begin{enumerate}
\setlength{\itemsep}{1pt}\setlength{\parsep}{0pt}\setlength{\topsep}{2pt}
\item \textbf{Correct.} Actors must return the log-probabilities of what they sampled, and the learner must use
them in a clipped ratio. Skipping this is the only choice in this study that destroyed a policy.
\item \textbf{Keep the data.} At the lags an actor pool of this size produces, do not reject stale samples by
version, by difficulty or by divergence. Each rejection rule we tried cost between 1.3 and 10.5 points.
\item \textbf{Watch divergence in nats.} Log $\Dhat$ by response-length bucket. It costs nothing, it ranks
samples almost exactly as the true sequence KL does, and unlike a lag it means the same thing after a change of
learning rate, batch size or task. On code, groups below about 0.2 nats, which is every level at lags up to 8,
were harmless; on GSM8K a median of 0.3 nats, reached at a lag of 1, already cost 9 points.
\item \textbf{If lag must grow, spend it on short responses.} When the actor pool outgrows the learner, the
long rollouts are both the stalest and the least tolerant. The selective experiment says to reverse that:
consume or dispatch long rollouts first and let short ones wait. We have tested the allocation, not a scheduler
that implements it.
\item \textbf{Batch rollouts by expected length.} This is where the asynchronous speed-up comes from.
\end{enumerate}

\section{Limitations}
\label{sec:limits}

The asynchronous system is emulated: lags follow from latencies measured on one GPU, not from a deployed actor
pool, and an implementation with a faster inference engine would shift the ratio of generation to update time.
One model family (at 1.5B and 7B) and one adapter configuration were used, and the second domain is one
arithmetic benchmark. The largest lags we imposed are 32 updates; a system with far more actors per learner
would go beyond them, and there a threshold might earn its keep. The scheduler recommended in \cref{sec:recipe}
follows from the allocation experiment but was not itself run. Soft down-weighting and V-trace-style
truncation, which the GAS paper compared to hard rejection, were not re-tested. Runs are short (36,000
samples), so effects that need long horizons are out of view. Held-out differences between well-behaved
configurations are within a few points. Finally, our on-policy learner
takes a single step per batch, which leaves its updates unclipped; this is why small lags can beat it, and a
multi-step on-policy baseline (our synchronous rounds) is the fairer reference for a deployed system.

\section{Related work}
\label{sec:related}

\textbf{Asynchronous RL and off-policy correction.} Decoupling acting from learning goes back to A3C
\citep{mnih2016a3c} and IMPALA \citep{espeholt2018impala}, whose V-trace truncates importance weights to trade
bias for variance. PPO \citep{schulman2017ppo} bounds the policy change that one batch can cause, an idea with
roots in conservative policy iteration \citep{kakade2002approximately} and TRPO \citep{schulman2015trpo}. For
language models, AReaL \citep{fu2025areal} runs fully asynchronous rollouts and caps the staleness of consumed
data at a fixed number of policy versions, while synchronous frameworks
\citep{sheng2025hybridflow,cao2025skyrl} optimise throughput within the collect-then-update loop. Our
contribution to this line is a measurement: for sequence policies, what a version cap is a proxy for is a
divergence that accumulates over generated tokens, and a cap in versions is a different constraint under every
learning rate, batch size and response length.

Further related work is discussed in \cref{app:related}.
\cref{app:claims} lists each claim of the GAS paper \citep{zhang2026gas} next to what we now measure.

\section{Conclusion}

The GAS paper was right that staleness and task structure interact and wrong about why and about what to do.
Staleness is a divergence between two policies that accumulates over generated tokens, and a clipped
importance ratio handles the amounts an ordinary asynchronous system produces. Discarding the stale samples
of hard tasks removes the data those tasks are learned from. What remains of GAS is its allocation
principle: give fresh weights to long responses.

\section*{Impact Statement}

This paper presents work whose goal is to advance the field of machine learning, specifically the efficiency and
reliability of asynchronous reinforcement learning for language models. Its main practical effect is to reduce
wasted computation: it identifies a failure mode that silently destroys training runs and shows that a class of
sample-rejection rules discards useful data. Code-generating models can be misused, but this work changes how
such models are trained, not what they can do, and we do not see societal consequences that need to be
highlighted beyond those of the field as a whole.

\bibliography{refs}

\begin{thebibliography}{29}
\providecommand{\natexlab}[1]{#1}
\providecommand{\url}[1]{\texttt{#1}}
\expandafter\ifx\csname urlstyle\endcsname\relax
  \providecommand{\doi}[1]{doi: #1}\else
  \providecommand{\doi}{doi: \begingroup \urlstyle{rm}\Url}\fi

\bibitem[Austin et~al.(2021)Austin, Odena, Nye, Bosma, Michalewski, Dohan,
  Jiang, Cai, Terry, Le, and Sutton]{austin2021mbpp}
Austin, J., Odena, A., Nye, M., Bosma, M., Michalewski, H., Dohan, D., Jiang,
  E., Cai, C., Terry, M., Le, Q., and Sutton, C.
\newblock Program synthesis with large language models.
\newblock \emph{arXiv preprint arXiv:2108.07732}, 2021.

\bibitem[Bengio et~al.(2009)Bengio, Louradour, Collobert, and
  Weston]{bengio2009curriculum}
Bengio, Y., Louradour, J., Collobert, R., and Weston, J.
\newblock Curriculum learning.
\newblock In \emph{International Conference on Machine Learning}, 2009.

\bibitem[Cao et~al.(2025)Cao, Hegde, Li, Griggs, Liu, Tang, Pan, Wang, Malik,
  Neubig, Hakhamaneshi, Liaw, Moritz, Zaharia, Gonzalez, and
  Stoica]{cao2025skyrl}
Cao, S., Hegde, S., Li, D., Griggs, T., Liu, S., Tang, E., Pan, J., Wang, X.,
  Malik, A., Neubig, G., Hakhamaneshi, K., Liaw, R., Moritz, P., Zaharia, M.,
  Gonzalez, J.~E., and Stoica, I.
\newblock {SkyRL-v0}: Train real-world long-horizon agents via reinforcement
  learning.
\newblock NovaSky technical report, 2025.

\bibitem[Chen et~al.(2021)Chen, Tworek, Jun, Yuan, Pinto, Kaplan, Edwards,
  Burda, Joseph, Brockman, et~al.]{chen2021humaneval}
Chen, M., Tworek, J., Jun, H., Yuan, Q., Pinto, H. P. d.~O., Kaplan, J.,
  Edwards, H., Burda, Y., Joseph, N., Brockman, G., et~al.
\newblock Evaluating large language models trained on code.
\newblock \emph{arXiv preprint arXiv:2107.03374}, 2021.

\bibitem[Cobbe et~al.(2021)Cobbe, Kosaraju, Bavarian, Chen, Jun, Kaiser,
  Plappert, Tworek, Hilton, Nakano, Hesse, and Schulman]{cobbe2021gsm8k}
Cobbe, K., Kosaraju, V., Bavarian, M., Chen, M., Jun, H., Kaiser, L., Plappert,
  M., Tworek, J., Hilton, J., Nakano, R., Hesse, C., and Schulman, J.
\newblock Training verifiers to solve math word problems.
\newblock \emph{arXiv preprint arXiv:2110.14168}, 2021.

\bibitem[Cortes et~al.(2010)Cortes, Mansour, and Mohri]{cortes2010learning}
Cortes, C., Mansour, Y., and Mohri, M.
\newblock Learning bounds for importance weighting.
\newblock In \emph{Advances in Neural Information Processing Systems}, 2010.

\bibitem[Cover \& Thomas(2006)Cover and Thomas]{cover2006elements}
Cover, T.~M. and Thomas, J.~A.
\newblock \emph{Elements of Information Theory}.
\newblock Wiley, 2 edition, 2006.

\bibitem[Dou et~al.(2024)Dou, Liu, Jia, Xiong, Zhou, Shen, Shan, Huang, Wang,
  Fan, Xi, Zhou, Ji, Zheng, Zhang, Huang, and Gui]{dou2024stepcoder}
Dou, S., Liu, Y., Jia, H., Xiong, L., Zhou, E., Shen, W., Shan, J., Huang, C.,
  Wang, X., Fan, X., Xi, Z., Zhou, Y., Ji, T., Zheng, R., Zhang, Q., Huang, X.,
  and Gui, T.
\newblock {StepCoder}: Improve code generation with reinforcement learning from
  compiler feedback.
\newblock \emph{arXiv preprint arXiv:2402.01391}, 2024.

\bibitem[Espeholt et~al.(2018)Espeholt, Soyer, Munos, Simonyan, Mnih, Ward,
  Doron, Firoiu, Harley, Dunning, Legg, and Kavukcuoglu]{espeholt2018impala}
Espeholt, L., Soyer, H., Munos, R., Simonyan, K., Mnih, V., Ward, T., Doron,
  Y., Firoiu, V., Harley, T., Dunning, I., Legg, S., and Kavukcuoglu, K.
\newblock {IMPALA}: Scalable distributed deep-{RL} with importance weighted
  actor-learner architectures.
\newblock In \emph{International Conference on Machine Learning}, 2018.

\bibitem[Fu et~al.(2025)Fu, Gao, Shen, Zhu, Mei, He, Xu, Wei, Mei, Wang, Yang,
  Yuan, and Wu]{fu2025areal}
Fu, W., Gao, J., Shen, X., Zhu, C., Mei, Z., He, C., Xu, S., Wei, G., Mei, J.,
  Wang, J., Yang, T., Yuan, B., and Wu, Y.
\newblock {AReaL}: A large-scale asynchronous reinforcement learning system for
  language reasoning.
\newblock \emph{arXiv preprint arXiv:2505.24298}, 2025.

\bibitem[Graves et~al.(2017)Graves, Bellemare, Menick, Munos, and
  Kavukcuoglu]{graves2017automated}
Graves, A., Bellemare, M.~G., Menick, J., Munos, R., and Kavukcuoglu, K.
\newblock Automated curriculum learning for neural networks.
\newblock In \emph{International Conference on Machine Learning}, 2017.

\bibitem[Hu et~al.(2022)Hu, Shen, Wallis, Allen-Zhu, Li, Wang, Wang, and
  Chen]{hu2022lora}
Hu, E.~J., Shen, Y., Wallis, P., Allen-Zhu, Z., Li, Y., Wang, S., Wang, L., and
  Chen, W.
\newblock {LoRA}: Low-rank adaptation of large language models.
\newblock In \emph{International Conference on Learning Representations}, 2022.

\bibitem[Hui et~al.(2024)Hui, Yang, Cui, Yang, Liu, Zhang, Liu, Zhang, Yu,
  Dang, et~al.]{hui2024qwencoder}
Hui, B., Yang, J., Cui, Z., Yang, J., Liu, D., Zhang, L., Liu, T., Zhang, J.,
  Yu, B., Dang, K., et~al.
\newblock {Qwen2.5-Coder} technical report.
\newblock \emph{arXiv preprint arXiv:2409.12186}, 2024.

\bibitem[Kakade \& Langford(2002)Kakade and Langford]{kakade2002approximately}
Kakade, S. and Langford, J.
\newblock Approximately optimal approximate reinforcement learning.
\newblock In \emph{International Conference on Machine Learning}, 2002.

\bibitem[Kong(1992)]{kong1992note}
Kong, A.
\newblock A note on importance sampling using standardized weights.
\newblock Technical Report 348, Department of Statistics, University of
  Chicago, 1992.

\bibitem[Le et~al.(2022)Le, Wang, Gotmare, Savarese, and Hoi]{le2022coderl}
Le, H., Wang, Y., Gotmare, A.~D., Savarese, S., and Hoi, S. C.~H.
\newblock {CodeRL}: Mastering code generation through pretrained models and
  deep reinforcement learning.
\newblock In \emph{Advances in Neural Information Processing Systems}, 2022.

\bibitem[Lian et~al.(2015)Lian, Huang, Li, and Liu]{lian2015asynchronous}
Lian, X., Huang, Y., Li, Y., and Liu, J.
\newblock Asynchronous parallel stochastic gradient for nonconvex optimization.
\newblock In \emph{Advances in Neural Information Processing Systems}, 2015.

\bibitem[Metelli et~al.(2018)Metelli, Papini, Faccio, and
  Restelli]{metelli2018pois}
Metelli, A.~M., Papini, M., Faccio, F., and Restelli, M.
\newblock Policy optimization via importance sampling.
\newblock In \emph{Advances in Neural Information Processing Systems}, 2018.

\bibitem[Mnih et~al.(2016)Mnih, Badia, Mirza, Graves, Lillicrap, Harley,
  Silver, and Kavukcuoglu]{mnih2016a3c}
Mnih, V., Badia, A.~P., Mirza, M., Graves, A., Lillicrap, T., Harley, T.,
  Silver, D., and Kavukcuoglu, K.
\newblock Asynchronous methods for deep reinforcement learning.
\newblock In \emph{International Conference on Machine Learning}, 2016.

\bibitem[Recht et~al.(2011)Recht, Re, Wright, and Niu]{recht2011hogwild}
Recht, B., Re, C., Wright, S., and Niu, F.
\newblock Hogwild!: A lock-free approach to parallelizing stochastic gradient
  descent.
\newblock In \emph{Advances in Neural Information Processing Systems}, 2011.

\bibitem[Schaul et~al.(2016)Schaul, Quan, Antonoglou, and
  Silver]{schaul2016prioritized}
Schaul, T., Quan, J., Antonoglou, I., and Silver, D.
\newblock Prioritized experience replay.
\newblock In \emph{International Conference on Learning Representations}, 2016.

\bibitem[Schulman et~al.(2015)Schulman, Levine, Abbeel, Jordan, and
  Moritz]{schulman2015trpo}
Schulman, J., Levine, S., Abbeel, P., Jordan, M., and Moritz, P.
\newblock Trust region policy optimization.
\newblock In \emph{International Conference on Machine Learning}, 2015.

\bibitem[Schulman et~al.(2017)Schulman, Wolski, Dhariwal, Radford, and
  Klimov]{schulman2017ppo}
Schulman, J., Wolski, F., Dhariwal, P., Radford, A., and Klimov, O.
\newblock Proximal policy optimization algorithms.
\newblock \emph{arXiv preprint arXiv:1707.06347}, 2017.

\bibitem[Shao et~al.(2024)Shao, Wang, Zhu, Xu, Song, Bi, Zhang, Zhang, Li, Wu,
  and Guo]{shao2024deepseekmath}
Shao, Z., Wang, P., Zhu, Q., Xu, R., Song, J., Bi, X., Zhang, H., Zhang, M.,
  Li, Y.~K., Wu, Y., and Guo, D.
\newblock {DeepSeekMath}: Pushing the limits of mathematical reasoning in open
  language models.
\newblock \emph{arXiv preprint arXiv:2402.03300}, 2024.

\bibitem[Sheng et~al.(2025)Sheng, Zhang, Ye, Wu, Zhang, Zhang, Peng, Lin, and
  Wu]{sheng2025hybridflow}
Sheng, G., Zhang, C., Ye, Z., Wu, X., Zhang, W., Zhang, R., Peng, Y., Lin, H.,
  and Wu, C.
\newblock {HybridFlow}: A flexible and efficient {RLHF} framework.
\newblock In \emph{European Conference on Computer Systems (EuroSys)}, 2025.

\bibitem[Shojaee et~al.(2023)Shojaee, Jain, Tipirneni, and
  Reddy]{shojaee2023ppocoder}
Shojaee, P., Jain, A., Tipirneni, S., and Reddy, C.~K.
\newblock Execution-based code generation using deep reinforcement learning.
\newblock \emph{Transactions on Machine Learning Research}, 2023.

\bibitem[van Erven \& Harremo{\"e}s(2014)van Erven and
  Harremo{\"e}s]{vanerven2014renyi}
van Erven, T. and Harremo{\"e}s, P.
\newblock R{\'e}nyi divergence and {Kullback--Leibler} divergence.
\newblock \emph{IEEE Transactions on Information Theory}, 60\penalty0
  (7):\penalty0 3797--3820, 2014.

\bibitem[Zhang(2026)]{zhang2026gas}
Zhang, X.
\newblock Gradient-aware scheduling: Coupling curriculum and staleness for
  async reinforcement learning.
\newblock In \emph{International Conference on Machine Learning}, 2026.

\bibitem[Zheng et~al.(2017)Zheng, Meng, Wang, Chen, Yu, Ma, and
  Liu]{zheng2017dcasgd}
Zheng, S., Meng, Q., Wang, T., Chen, W., Yu, N., Ma, Z.-M., and Liu, T.-Y.
\newblock Asynchronous stochastic gradient descent with delay compensation.
\newblock In \emph{International Conference on Machine Learning}, 2017.

\end{thebibliography}
\bibliographystyle{icml2026}

\newpage
\appendix
\onecolumn
\section{Proofs}
\label{app:proofs}

\begin{proof}[Proof of Proposition 1]
The first claim is the chain rule for relative entropy \citep{cover2006elements} applied to the autoregressive
factorisation, with the sum running to the stopping time. For the second, condition on the history:
$\E_b\bigl[\prod_{t\le T}w_t^2\bigr]=\E_b\bigl[\prod_{t<T}w_t^2\cdot\E_b[w_T^2\,|\,y_{<T}]\bigr]\le
e^{\rho}\,\E_b\bigl[\prod_{t<T}w_t^2\bigr]$, and induct.
\end{proof}

\begin{proof}[Proof of Proposition 2]
For a fixed prompt, $\hat g_{\mathrm{naive}}-g=\sum_y\bigl(\pi_b(y|x)-\pi_\theta(y|x)\bigr)A\,\nabla\log\pi_\theta(y|x)$,
whose norm is at most $2M\cdot\TV(\pi_b,\pi_\theta)\le M\sqrt{2D(x)}$ by Pinsker's inequality; Jensen's
inequality over $x$ finishes it.
\end{proof}

\begin{proof}[Proof of Proposition 3]
$\E_b[w]=1$ and $\E_b[w^2]=e^{D_2}$; the limit follows from the law of large numbers \citep{kong1992note}, and
the variance bound from $\E_b\bigl[w^2\lVert A\,\nabla\log\pi_\theta\rVert^2\bigr]\le M^2e^{D_2}$
\citep{cortes2010learning}.
\end{proof}

\section{A multiplexed engine for many small RL runs}
\label{app:engine}

A staleness study needs many seeds of many conditions, each a short RL run on a small model. Run one per
process and a modern accelerator sits mostly idle: decoding a few hundred sequences one token at a time issues
thousands of tiny kernels per step, and we measured no gain from co-locating processes on a GPU. We instead run
$K=16$ independent experiments inside one process per GPU.

\textbf{Stacked adapters.} Every targeted linear layer holds LoRA factors of shape $K\times r\times
d_{\mathrm{in}}$ and $K\times d_{\mathrm{out}}\times r$. A batch is laid out run-major with equal block sizes, so
the adapter path is two batched matrix products for any $K$; gradients land in each run's own slice, and a
per-slice Adam step with per-slice gradient clipping keeps the runs independent. Runs are coroutines that yield
requests (generate, execute, score, update); the server executes the request kind most runs are waiting on,
which keeps the runs in phase.

\textbf{Decoding.} Two changes mattered more than any other. The stock grouped-query attention path
materialises keys and values repeated to the number of query heads whenever a padding mask is present, which
copies the whole cache on every decode step; we compute grouped attention directly. And since the $G$ samples
of a prompt share its prefix, the prompt's keys and values are stored once per prompt and only generated tokens
are stored per sample, appended in place.

\textbf{Scoring and updates.} Behaviour log-probabilities are recomputed by teacher forcing with the same code
path the learner uses, so that the ratio is exactly one at zero lag. The vocabulary projection is evaluated in
float32 in chunks, with the gradient with respect to the final hidden state computed chunk by chunk before one
backward pass through the trunk.

\textbf{Test execution.} Candidate programs run in forked children of pre-initialised worker processes
(resource limits, an empty scratch directory, destructive calls disabled), which removed interpreter start-up
from the critical path: 3,840 programs execute in under a second.

Together these raised throughput from about 16 to about 85 sampled-and-trained programs per second per GPU,
with all eight GPUs at or near full utilisation for the duration of the study. We verified the engine against
the unmodified model: greedy continuations agree token for token up to floating-point ties, and teacher-forced
log-probabilities agree to within bfloat16 rounding.

\section{Hyperparameters}
\label{app:hparams}

\begin{table}[h]
\caption{Settings used throughout.}
\label{tab:hparams}
\centering
\small
\begin{tabular}{lp{0.78\linewidth}}
\toprule
Setting & Value \\
\midrule
Base model & Qwen2.5-Coder-1.5B-Instruct; Qwen2.5-Coder-7B-Instruct; Qwen2.5-1.5B-Instruct for GSM8K \\
Adapters & LoRA rank 16, $\alpha=32$, no dropout, on q/k/v/o and gate/up/down projections \\
Batch & 30 prompt groups $\times$ 8 samples per learner update \\
Sampling & temperature 1, no top-$k$/top-$p$, at most 256 new tokens (320 for GSM8K) \\
Objective & token-mean clipped surrogate, $\epsilon=0.2$, behaviour-policy ratios, no KL term \\
Advantage & $(r-\mathrm{mean})/\mathrm{std}$ within the group of 8; groups with identical rewards contribute nothing \\
Optimiser & AdamW, $\beta=(0.9,0.99)$, no weight decay, 5 warm-up updates, gradient-norm clip 1.0 \\
Learning rates & $10^{-4}$ (default), $5\times10^{-5}$, $2\times10^{-4}$; $5\times10^{-5}$ for the 7B model \\
Length & 150 learner updates; 100 for the emulated asynchronous system and GSM8K; 80 for the 7B model \\
Curriculum & uniform over five prefix-revelation levels unless stated \\
Async emulation & 8 actors, 15 groups of one level per rollout, $2.5\,\mathrm{s}+0.04\,\mathrm{s}\times$ decode steps, 1\,s per update \\
Gates & cap: lag $\le\eta$; CSC: lag $\le\eta_{\mathrm{base}}e^{-\lambda d}$; divergence: $\Dhat\le\delta$ \\
Evaluation & greedy pass@1 on MBPP test (499) and HumanEval (164), every 50 updates \\
\bottomrule
\end{tabular}
\end{table}

\section{Claims of the GAS paper against what we measure}
\label{app:claims}

\begin{table}[h]
\caption{Each claim of the GAS paper and its status.}
\label{tab:claims}
\centering
\small
\begin{tabular}{p{0.34\linewidth}p{0.6\linewidth}}
\toprule
Earlier claim & This study \\
\midrule
GAS raises Pass@1 from 39.7 to 60.1\%. & Not reproduced. Those numbers were measured on the training problems. On held-out MBPP every trained variant scores 53 to 61\%, from 52.1\% untrained. \\
2.3$\times$ the throughput of synchronous GRPO. & 1.9$\times$ as many updates per second in a calibrated emulation, from continuous actors and length-homogeneous rollouts, not from gating; a given pass rate is reached 1.1 to 1.3$\times$ sooner. \\
Naive asynchronous training loses 8 points. & Stronger: without the behaviour-policy ratio, 7 of 26 runs collapse to a zero pass rate. \\
Uniform staleness control trails the coupled rule. & A version cap of 4 loses 1.3 points on-policy; the coupled rule loses 7.4. \\
CSC is the most important component (18 points). & Adding CSC to a corrected asynchronous learner lowers on-policy pass rate by 7.4 points and held-out MBPP by 6.3. It rejects all groups from levels 3 to 5. \\
$\lambda_{\max}(H_d)=O(e^{\alpha d})$ with $\alpha=0.915$. & Fisher top eigenvalue is 2 to 9 times its level-1 value with no trend (fitted rate 0.06); the trace grows 5 to 8 times, tracking length. \\
Optimal budget $\eta^\star(d)=\eta_{\mathrm{base}}e^{-\alpha d/2}$. & The derivation does not hold: the stated programme is linear and has corner solutions, and the proof changes objective to reach the exponent. Empirically no budget is needed at lags up to 8. \\
Staleness tolerance falls with difficulty. & Supported as allocation: at lag 32, stale hard levels lose 5.8 points and stale easy levels 0.6. The driver is generated length ($D\propto L^{0.98}\tau^{1.30}$). \\
Hard rejection beats down-weighting. & Not re-tested. Hard rejection at every threshold we tried lost to no rejection. \\
Bandit curriculum (ACB) adds 13 points. & The original bandit was not re-implemented. A signal-proportional curriculum, a fixed schedule and uniform level mixing all end with a lower from-scratch pass rate than training from scratch only (66.5 to 68.4\% against 74.5\%) and the same held-out accuracy. \\
Execution-aware budgets (EAAS). & Not evaluated as specified. Sandbox time here is about 2\,ms per program; generation length is what sets lag (3.4 updates at level 1, 6.0 at level 5). \\
Transfer to a 9B model and to GSM8K. & The 9B model was not re-run. A 7B model of the same family reproduces the pattern (\cref{tab:big}). On GSM8K with a 1.5B model, RL works (26.2 to 71.1\% test accuracy) and staleness is far costlier than on code: a lag of 4 costs 12 points of test accuracy with the clipped ratio and nearly everything without it. \\
\bottomrule
\end{tabular}
\end{table}

\section{Additional results}
\label{app:extra}

\begin{figure*}[h]
\centering
\includegraphics[width=0.9\textwidth]{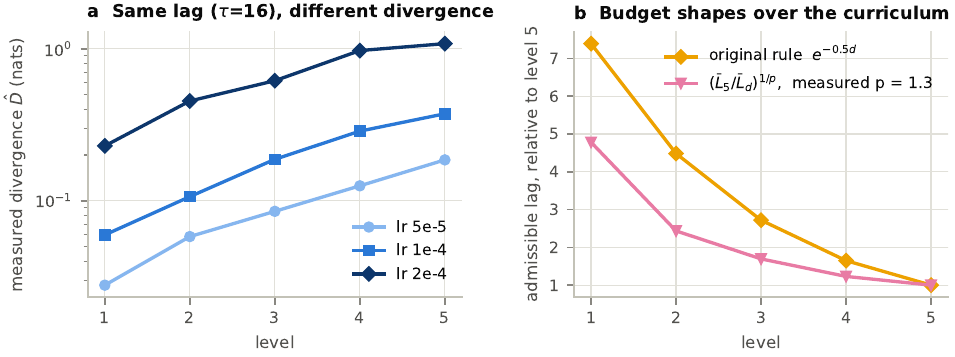}
\caption{\textbf{A lag is not a unit.} (a) Measured group divergence $\Dhat$ at the same lag of 16 updates, by
level and learning rate: it spans a factor of 39. (b) The original exponential rule against the budget shape
implied by \cref{eq:budget} with the measured generated lengths and lag exponent. Over five levels the two are
hard to tell apart.}
\label{fig:budget}
\end{figure*}

\begin{table*}[h]
\caption{Uniform lag with the clipped behaviour-policy ratio, learning rate $10^{-4}$, four seeds, 95\%
intervals. The untrained model scores 52.1\% on MBPP test and 69.5\% on HumanEval.}
\label{tab:controlled}
\centering
\small
\begin{tabular}{lcccccc}
\toprule
Lag $\tau$ & 0 & 2 & 4 & 8 & 16 & 32 \\
\midrule
On-policy pass rate (\%) & \pmt{80.8}{0.9} & \pmt{82.2}{1.6} & \pmt{83.2}{1.0} & \pmt{81.1}{1.5} & \pmt{78.3}{0.8} & \pmt{73.1}{0.7} \\
Delay-only prediction (\%) & 80.8 & 80.7 & 80.5 & 80.4 & 79.5 & 78.5 \\
MBPP test pass@1 (\%) & \pmt{58.4}{2.0} & \pmt{58.6}{3.5} & \pmt{59.5}{3.7} & \pmt{61.0}{2.1} & \pmt{57.7}{1.1} & \pmt{56.9}{1.3} \\
HumanEval pass@1 (\%) & \pmt{69.4}{3.3} & \pmt{73.6}{5.2} & \pmt{72.1}{2.8} & \pmt{73.6}{2.8} & \pmt{72.6}{4.6} & \pmt{71.8}{1.7} \\
\bottomrule
\end{tabular}
\end{table*}

\begin{table*}[h]
\caption{Selective staleness over curriculum levels (on-policy pass rate over updates 120 to 150 and held-out
pass@1, \%, four seeds, 95\% intervals). Level 3 is always fresh in the selective rows.}
\label{tab:selective}
\centering
\small
\begin{tabular}{lccccc}
\toprule
Stale levels (lag) & All levels & Levels 1--2 & Levels 4--5 & MBPP test & HumanEval \\
\midrule
none (on-policy) & \pmt{80.8}{0.9} & \pmt{90.4}{1.9} & \pmt{71.8}{2.0} & \pmt{58.4}{2.0} & \pmt{69.4}{3.3} \\
easy, 1--2 ($\tau=16$) & \pmt{80.3}{2.5} & \pmt{89.4}{1.8} & \pmt{72.0}{3.5} & \pmt{58.9}{3.2} & \pmt{73.5}{1.7} \\
hard, 4--5 ($\tau=16$) & \pmt{80.9}{1.5} & \pmt{92.1}{0.1} & \pmt{70.1}{2.1} & \pmt{59.6}{2.0} & \pmt{73.0}{2.2} \\
all ($\tau=16$) & \pmt{78.3}{0.8} & \pmt{90.1}{1.3} & \pmt{67.1}{1.8} & \pmt{57.7}{1.1} & \pmt{72.6}{4.6} \\
easy, 1--2 ($\tau=32$) & \pmt{80.9}{1.9} & \pmt{89.8}{1.3} & \pmt{73.1}{4.4} & \pmt{58.0}{1.0} & \pmt{74.1}{1.3} \\
hard, 4--5 ($\tau=32$) & \pmt{78.4}{1.9} & \pmt{91.0}{2.0} & \pmt{66.0}{3.1} & \pmt{58.8}{4.5} & \pmt{75.5}{6.9} \\
all ($\tau=32$) & \pmt{73.1}{0.7} & \pmt{87.0}{1.2} & \pmt{60.3}{1.2} & \pmt{56.9}{1.3} & \pmt{71.8}{1.7} \\
\bottomrule
\end{tabular}
\end{table*}

\textbf{Difficulty or length?} Prefix levels confound difficulty with response length, so we repeated the
experiment on from-scratch prompts only. The training tasks were split at the median of the untrained policy's
pass rate (easy or hard) or of its solution length (short or long), and one half was trained on at a lag of 16
(\cref{fig:selective}(c), \cref{tab:scratch}). Stale hard tasks cost 14.3 points on the hard half, and stale
easy tasks 3.2 on the easy half. Stale long tasks cost 15.6 points on the long half, and stale short tasks 2.3
on the short half. The two splits tell the same story and cannot be separated here, because hard tasks are
long: the hard half averages 70 to 85 generated tokens against 43 to 61 for the easy half. One observation
argues against reading the asymmetry as divergence alone. The median measured divergence of the stale half is
about the same in all four conditions, 0.55 to 0.71 nats. What differs is headroom: the easy half is at 97\%
and has little left to learn, so there is little for staleness to take away. Staleness costs where learning is
still happening.

\begin{table}[h]
\caption{From-scratch prompts only, 100 updates: on-policy pass rate over updates 70 to 100 (\%, four seeds,
95\% intervals). ``Fresh'' is the same half's pass rate in the run where the other half is the stale one.}
\label{tab:scratch}
\centering
\small
\setlength{\tabcolsep}{3pt}
\begin{tabular}{lccc}
\toprule
Stale half & All tasks & Stale half & Fresh \\
\midrule
none & \pmt{71.9}{7.5} & -- & -- \\
easy tasks & \pmt{71.1}{4.0} & \pmt{94.0}{3.0} & \pmt{97.2}{1.7} \\
hard tasks & \pmt{65.9}{5.2} & \pmt{30.7}{6.4} & \pmt{45.0}{7.4} \\
short tasks & \pmt{72.8}{4.1} & \pmt{77.7}{3.5} & \pmt{80.0}{3.0} \\
long tasks & \pmt{66.1}{3.6} & \pmt{52.2}{2.6} & \pmt{67.8}{6.1} \\
all tasks & \pmt{58.9}{4.3} & \pmt{58.9}{4.3} & \pmt{71.9}{7.5} \\
\bottomrule
\end{tabular}
\end{table}

\begin{figure*}[h]
\centering
\includegraphics[width=\textwidth]{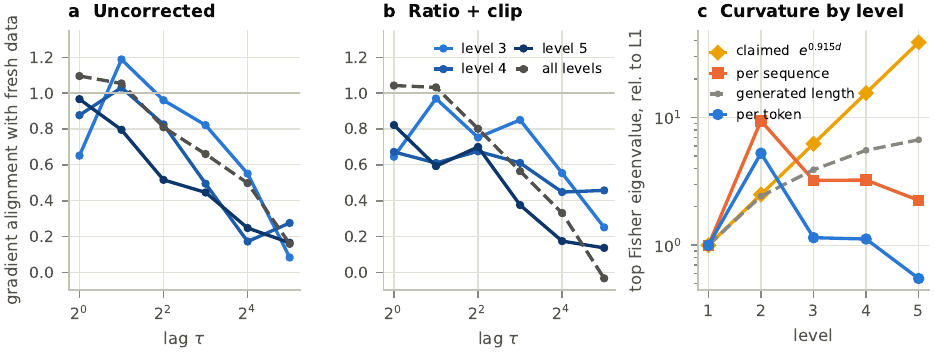}
\caption{\textbf{Gradient alignment and curvature.} (a, b) Cosine between the policy gradient computed at the
current weights from stale samples and from fresh samples, divided by the cosine between two independent fresh
batches, for the uncorrected and the clipped estimator (768 samples per estimate, two checkpoints). (c) Top
eigenvalue of the sequence-level Fisher information by level, relative to level 1, against the exponential
growth claimed by GAS.}
\label{fig:grad}
\end{figure*}

\textbf{More actors, larger lags.} With 32 actors the same learner sees lags of 18 to 22 updates (95th
percentile 31), the range where the controlled experiments found a cost (\cref{tab:highlag}). After 50 updates
the unfiltered learner is again the best, at \pmt{69.1}{1.0}\% on-policy. A cap of 16 keeps a third of the
groups and reaches 66.3\%. A cap of 4 and the original rule keep nothing and do not learn. The divergence gate
is the interesting case: it keeps 15\% of the groups and reaches \pmt{68.4}{1.6}\%, level with keeping
everything, so the statistic does pick out the samples that matter. It still does not beat keeping them all.

\textbf{The prefix curriculum does not help.} Training on from-scratch prompts only, with the same number of
updates, ends with a higher from-scratch on-policy pass rate than mixing the five levels uniformly
(\pmt{78.3}{2.9} against \pmt{71.8}{4.1}\%) and the same held-out accuracy (\pmt{59.7}{1.5} against
\pmt{58.4}{2.0}\% on MBPP, \pmt{72.0}{4.0} against \pmt{69.4}{3.3}\% on HumanEval). A fixed easy-to-hard
schedule and a curriculum that samples levels in proportion to their within-group reward variance, a simplified
stand-in for the original bandit, do no better (\cref{tab:curric}).

\textbf{Held-out gains are modest and learning-rate sensitive.} Every trained configuration lands between 53
and 61\% on MBPP test, from 52.1\% untrained. On HumanEval, whose format differs from the training data,
$5\times10^{-5}$ improves on the untrained model (\pmt{76.1}{0.9} against 69.5\%), $10^{-4}$ does not, and
$2\times10^{-4}$ degrades it (\pmt{65.5}{4.4}\%). Stale-data runs, whose steps are clipped, hold HumanEval
better than the on-policy run at the same learning rate (\cref{tab:controlled}).

\begin{table}[h]
\caption{GSM8K, learning rate $10^{-4}$, after 100 updates: on-policy pass rate over updates 70 to 100 and
accuracy on 500 held-out test problems (95\% intervals across $n$ seeds); $\Dhat$ is the median group
divergence in nats. On-policy training at
$5\times10^{-5}$ and $2\times10^{-4}$ reaches 71.0 and 70.1\% on the test problems (two seeds each).}
\label{tab:gsm}
\centering
\small
\setlength{\tabcolsep}{2.5pt}
\begin{tabular}{lcccc}
\toprule
Condition & $n$ & On-policy & Test & $\Dhat$ \\
\midrule
untrained & -- & -- & 26.2 & -- \\
on-policy & 8 & \pmt{74.0}{2.0} & \pmt{71.1}{1.5} & 0 \\
lag 1, clipped & 4 & \pmt{65.4}{10.9} & \pmt{64.9}{2.8} & 0.32 \\
lag 2, clipped & 4 & \pmt{54.8}{25.8} & \pmt{53.9}{21.8} & 0.30 \\
lag 4, clipped & 8 & \pmt{57.0}{8.4} & \pmt{59.2}{6.7} & 0.57 \\
lag 8, clipped & 4 & \pmt{50.8}{12.3} & \pmt{58.9}{11.6} & 0.90 \\
lag 16, clipped & 8 & \pmt{39.1}{3.8} & \pmt{49.4}{5.0} & 1.74 \\
\midrule
lag 1, uncorrected & 2 & 13, 74 & 0, 69 & -- \\
lag 4, uncorrected & 4 & 6.7 & 11.5 & -- \\
\bottomrule
\end{tabular}
\end{table}

\begin{table*}[h]
\caption{Qwen2.5-Coder-7B-Instruct, learning rate $5\times10^{-5}$: on-policy pass rate over updates 50 to 80
and held-out pass@1 at update 80 (\%, 95\% intervals). The untrained model scores 76.8\% on MBPP test and
86.0\% on HumanEval. All stale rows except ``uncorrected'' use the clipped ratio. At $10^{-4}$ the on-policy
learner reaches \pmt{89.3}{0.7}\%, a lag of 16 gives \pmt{84.9}{0.8}\%, and stale hard levels at a lag of 32
finish at \pmt{77.5}{2.9}\% on levels 4--5 against \pmt{83.3}{2.1}\% on-policy.}
\label{tab:big}
\centering
\small
\begin{tabular}{lcccccc}
\toprule
7B model & Seeds & All levels & Levels 1--2 & Levels 4--5 & MBPP test & HumanEval \\
\midrule
on-policy & 4 & \pmt{89.4}{0.3} & \pmt{94.9}{1.7} & \pmt{84.0}{0.8} & \pmt{75.7}{0.8} & \pmt{88.7}{1.0} \\
lag 4 & 3 & \pmt{86.8}{3.1} & \pmt{93.9}{1.8} & \pmt{79.7}{5.1} & \pmt{77.1}{4.5} & \pmt{87.2}{1.5} \\
lag 16 & 4 & \pmt{84.3}{0.8} & \pmt{92.9}{0.9} & \pmt{76.0}{1.7} & \pmt{77.6}{1.2} & \pmt{85.2}{0.5} \\
lag 32 & 3 & \pmt{82.1}{2.3} & \pmt{91.7}{1.0} & \pmt{72.9}{4.5} & \pmt{77.2}{1.0} & \pmt{85.8}{0.9} \\
easy levels stale (32) & 4 & \pmt{87.7}{0.9} & \pmt{93.5}{1.0} & \pmt{81.9}{3.1} & \pmt{77.0}{1.7} & \pmt{87.2}{3.1} \\
hard levels stale (32) & 4 & \pmt{84.6}{1.6} & \pmt{93.8}{1.3} & \pmt{75.2}{3.0} & \pmt{76.7}{3.0} & \pmt{86.0}{1.8} \\
lag 16, uncorrected & 3 & \pmt{86.2}{2.3} & \pmt{92.9}{2.1} & \pmt{80.3}{2.1} & \pmt{73.6}{7.6} & \pmt{86.4}{6.1} \\
\midrule
async, no gate & 4 & \pmt{87.8}{1.5} & \pmt{95.1}{2.0} & \pmt{80.9}{2.6} & \pmt{77.3}{0.7} & \pmt{86.1}{0.9} \\
async, cap $\tau\le4$ & 4 & \pmt{85.6}{1.4} & \pmt{94.1}{1.8} & \pmt{77.4}{1.6} & \pmt{76.8}{2.7} & \pmt{86.9}{1.9} \\
async, CSC (8, 0.5) & 4 & \pmt{82.5}{1.6} & \pmt{92.4}{1.5} & \pmt{73.3}{3.0} & \pmt{77.4}{1.1} & \pmt{85.7}{1.0} \\
\bottomrule
\end{tabular}
\end{table*}

\clearpage

\begin{table}[h]
\caption{Selective staleness at a lag of 16 with eight seeds: on-policy pass rate over updates 70 to 100 (\%,
95\% intervals). Four of the eight seeds per row ran 100 updates and four ran 150. A lag of 1 with the clipped
ratio gives \pmt{79.5}{2.7}\% over all levels (4 seeds).}
\label{tab:eight}
\centering
\small
\begin{tabular}{lcccc}
\toprule
Stale levels (lag 16) & Seeds & All levels & Levels 1--2 & Levels 4--5 \\
\midrule
none (on-policy) & 8 & \pmt{79.2}{1.0} & \pmt{90.1}{1.8} & \pmt{69.3}{1.5} \\
easy, 1--2 & 8 & \pmt{79.2}{1.4} & \pmt{89.5}{1.3} & \pmt{69.8}{2.4} \\
hard, 4--5 & 8 & \pmt{76.6}{0.9} & \pmt{90.3}{1.4} & \pmt{63.5}{2.2} \\
all & 8 & \pmt{73.0}{1.0} & \pmt{87.4}{1.6} & \pmt{60.0}{1.2} \\
\bottomrule
\end{tabular}
\end{table}

\begin{table}[h]
\caption{Emulated system with 32 actors (mean lag 18 to 22 updates) after 50 learner updates: on-policy pass
rate over updates 30 to 50 and held-out MBPP pass@1 at update 50 (\%, four seeds, 95\% intervals). All rows
reach 50 updates in 56\,s of virtual time.}
\label{tab:highlag}
\centering
\small
\begin{tabular}{lccccc}
\toprule
Learner (32 actors) & Kept & All levels & Level 5 & MBPP test & Median $\Dhat$, level 5 \\
\midrule
Asynchronous, no gate & 100\% & \pmt{69.1}{1.0} & \pmt{52.2}{4.2} & \pmt{54.8}{1.3} & 0.14 \\
Version cap, $\tau\le16$ & 33\% & \pmt{66.3}{1.1} & \pmt{48.5}{8.0} & \pmt{53.9}{0.7} & 0.10 \\
Version cap, $\tau\le4$ & 0\% & \pmt{64.2}{2.2} & \pmt{46.9}{4.1} & \pmt{52.6}{0.6} & 0.02 \\
CSC (8, 0.5), original & 0\% & \pmt{63.9}{1.7} & \pmt{46.2}{6.8} & \pmt{52.6}{0.6} & 0.03 \\
Divergence gate, $\Dhat\le0.03$ & 15\% & \pmt{68.4}{1.6} & \pmt{51.9}{4.9} & \pmt{54.5}{1.0} & 0.77 \\
\bottomrule
\end{tabular}
\end{table}

\begin{table}[h]
\caption{Curriculum variants under on-policy training: from-scratch on-policy pass rate over updates 70 to 100
and held-out pass@1 at update 100 (\%, 95\% intervals).}
\label{tab:curric}
\centering
\small
\begin{tabular}{lcccc}
\toprule
Curriculum (100 updates) & Seeds & From-scratch on-policy & MBPP test & HumanEval \\
\midrule
uniform over five levels & 8 & \pmt{67.1}{2.6} & \pmt{58.5}{0.7} & \pmt{71.6}{1.4} \\
from scratch only & 4 & \pmt{74.5}{2.8} & \pmt{58.6}{1.8} & \pmt{72.9}{3.4} \\
fixed easy-to-hard schedule & 4 & \pmt{66.5}{9.4} & \pmt{58.0}{2.0} & \pmt{71.8}{4.8} \\
signal-proportional & 4 & \pmt{68.4}{4.6} & \pmt{59.6}{1.3} & \pmt{74.5}{1.7} \\
\bottomrule
\end{tabular}
\end{table}

\section{Further related work}
\label{app:related}

\textbf{Importance weighting.} That the variance of importance-weighted estimators is governed by a R\'enyi
divergence, and that effective sample size is its exponential, is classical
\citep{kong1992note,cortes2010learning} and has been used to build policy-optimisation objectives
\citep{metelli2018pois}. We use it only to explain where an exponential law does and does not belong in a
staleness budget.

\textbf{Staleness in distributed optimisation.} Asynchronous SGD tolerates bounded delay
\citep{recht2011hogwild,lian2015asynchronous}, and delay-compensated variants correct stale gradients with
curvature information \citep{zheng2017dcasgd}. The GAS paper argued along those lines,
through the Hessian of the policy objective. In policy optimisation the data distribution itself moves with the
parameters, and we find the distributional view both simpler and predictive.

\textbf{RL for code and curricula.} Execution feedback has been used as an RL signal for code models
\citep{le2022coderl,shojaee2023ppocoder}, and StepCoder \citep{dou2024stepcoder} introduced the
completion-style curriculum whose prefix-revelation form we inherit. Curriculum learning
\citep{bengio2009curriculum} and bandit formulations of it \citep{graves2017automated} motivate the original
paper's difficulty selection; prioritised replay \citep{schaul2016prioritized} is the classical precedent for
treating samples unequally. We test the curriculum component only as far as needed to interpret the staleness
results.

\end{document}